\documentclass[11pt]{article}

\usepackage[preprint]{acl-style-files/acl}
\usepackage{times}
\usepackage{latexsym}
\usepackage{microtype}
\usepackage{inconsolata}
\usepackage{booktabs}
\usepackage{amsmath}
\usepackage{amssymb}
\usepackage{algorithm}
\usepackage{algpseudocode}
\usepackage{graphicx}
\usepackage{stfloats}
\usepackage{xcolor}
\usepackage{url}
\usepackage{xspace}
\usepackage{tikz}
\usepackage{fontawesome5}
\usetikzlibrary{arrows.meta,backgrounds,calc,fit,positioning,shapes.geometric}

\newcommand{\method}{\textsc{SemCDCL}\xspace}

\title{\method: Conflict-Driven Semantic Backjumping for Efficient Language Model Reasoning}

\author{
Jia Song$^{1}$,
Chaoyang Zhang$^{2}$,
Wei Liu$^{1}$,
Xiang Li$^{1}$,
Lei Wang$^{1}$\\
$^{1}$School of Artificial Intelligence, Jilin University\\
$^{2}$School of Mathematics and Computer Science, Fuzhou University
}

\begin{document}
\maketitle

\begin{abstract}
Test-time reasoning methods usually repair a failed language-model trace by
restarting, resampling its last step, or expanding a search tree.  These
strategies discard a useful signal: a verifier's failure often implicates a
small, non-local subset of earlier decisions.  We introduce \method, a
model-agnostic inference algorithm that treats reasoning as dependency-aware
search.  Each generated step declares the prior claims on which it depends.
When verification fails, \method extracts a minimized conflict set, learns a
\emph{nogood} that blocks semantically equivalent combinations of claims, and
backjumps to the most recent implicated decision.  Conservative
semantic matching makes nogoods reusable without assuming exact string
identity.  We give sufficient conditions for safe pruning and completeness
relative to a finite abstract search space.  In a controlled study with
matched proposal order, \method reduces decision expansions by up to
3.12$\times$ over chronological repair, and the gain grows with
dependency span.  On four reasoning benchmarks, where all methods traverse the
same candidate lattice, \method reaches 63.8\% mean accuracy with 14.8\% fewer
generated tokens than chronological repair (63.4\%), while keeping unsafe
pruning below 1\%.  These results suggest that verifier feedback should be
used not only to score traces, but also to learn which combinations of
decisions must not be revisited.
\end{abstract}

\section{Introduction}

Chain-of-thought prompting exposes intermediate reasoning and substantially
improves language-model performance on multi-step tasks
\citep{wei2022chain,kojima2022large}.  Sampling multiple chains and selecting
by agreement or a verifier further improves accuracy
\citep{wang2023self,cobbe2021training}, and more structured methods search over
thoughts using breadth-first search, Monte Carlo tree search, or verbal
reflection \citep{yao2023tree,hao2023reasoning,shinn2023reflexion}.  These
methods differ in how they propose and score candidates, but most share a
\emph{chronological} repair policy: after a failure is detected at step $t$,
they revise step $t$, truncate a suffix, or begin a new trace.  Chronological
repair works well when the step that exposes an error is also the step that
caused it.  It is wasteful when failures have long-range causes.  Consider a
geometry solution in which step 14 applies a theorem whose precondition was
incorrectly asserted in step 4.  Repeatedly rewriting steps 13--14 cannot
repair the proof, because every rewrite still inherits the faulty assertion.
Restarting can repair it, but pays again for the unrelated steps and may
reproduce the same assertion in different words.  A process verifier may
correctly flag the invalid theorem application, yet a scalar score attached to
step 14 neither says \emph{where search should resume} nor prevents the same
mistake on the next attempt.

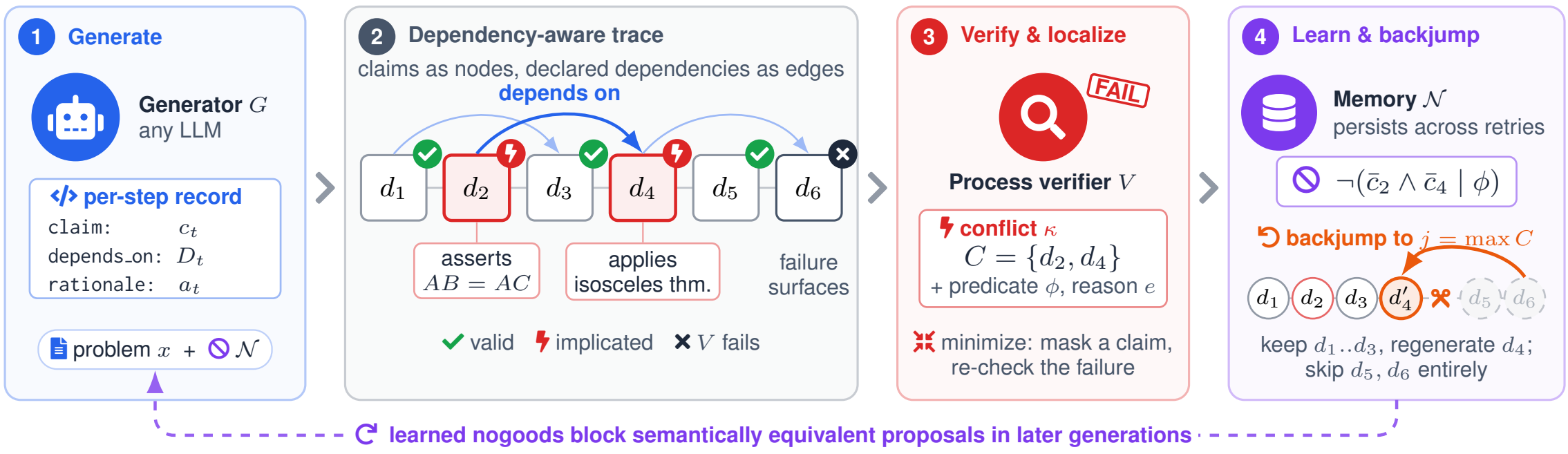
\begin{figure*}[t]
\centering
\resizebox{0.98\textwidth}{!}{
\definecolor{cBlue}{HTML}{2563EB}
\definecolor{cSlate}{HTML}{475569}
\definecolor{cRed}{HTML}{DC2626}
\definecolor{cViolet}{HTML}{7C3AED}
\definecolor{cOrange}{HTML}{EA580C}
\definecolor{cGreen}{HTML}{16A34A}
\definecolor{cInk}{HTML}{1E293B}
\def\ftiny{\fontsize{7}{8}\selectfont}
\begin{tikzpicture}[
  font=\sffamily\scriptsize,
  >=Latex,
  panel/.style={rounded corners=5pt, line width=0.7pt},
  badge/.style={circle, fill=#1, text=white, inner sep=0pt,
    minimum size=4.2mm, font=\sffamily\scriptsize\bfseries},
  ptitle/.style={anchor=west, text=#1, font=\sffamily\scriptsize\bfseries},
  bigicon/.style={circle, fill=#1, text=white, inner sep=0pt,
    minimum size=10mm, font=\Large},
  card/.style={rounded corners=2.5pt, draw=#1, fill=white, line width=0.6pt},
  stepnode/.style={rounded corners=2.5pt, draw=cSlate!60, fill=white,
    line width=0.7pt, minimum width=7.4mm, minimum height=7.4mm,
    inner sep=0pt, font=\sffamily\footnotesize},
  status/.style={circle, fill=#1, text=white, inner sep=0pt,
    minimum size=3.3mm, font=\tiny},
  mini/.style={circle, draw=cSlate!60, fill=white, line width=0.6pt,
    minimum size=4.6mm, inner sep=0pt, font=\sffamily\ftiny},
  dep/.style={->, line width=0.6pt, draw=cBlue!45},
  seq/.style={line width=0.6pt, draw=cSlate!35},
  note/.style={text=cSlate, font=\sffamily\ftiny, align=center},
]
\def\H{4.45}

\draw[panel, draw=cBlue!35,   fill=cBlue!3]   (0,0)     rectangle (3.4,-\H);
\draw[panel, draw=cSlate!30,  fill=cSlate!3]  (3.85,0)  rectangle (9.65,-\H);
\draw[panel, draw=cRed!35,    fill=cRed!3]    (10.1,0)  rectangle (13.4,-\H);
\draw[panel, draw=cViolet!35, fill=cViolet!3] (13.85,0) rectangle (17.65,-\H);

\node[badge=cBlue]        at (0.36,-0.34)  {1};
\node[ptitle=cBlue]       at (0.58,-0.34)  {Generate};
\node[badge=cSlate]       at (4.21,-0.34)  {2};
\node[ptitle=cSlate]      at (4.43,-0.34)  {Dependency-aware trace};
\node[badge=cRed]         at (10.46,-0.34) {3};
\node[ptitle=cRed]        at (10.68,-0.34) {Verify \& localize};
\node[badge=cViolet]      at (14.21,-0.34) {4};
\node[ptitle=cViolet]     at (14.43,-0.34) {Learn \& backjump};

\foreach \x in {3.625, 9.875, 13.625}
  \node[text=cSlate!60, font=\large] at (\x,-2.05) {\faChevronRight};

\node[bigicon=cBlue] (gen) at (0.8,-1.25) {\faRobot};
\node[anchor=west, align=left, text=cInk] at (1.38,-1.1)
  {\textbf{Generator} $G$};
\node[anchor=west, note, align=left] at (1.38,-1.42) {any LLM};

\draw[card=cBlue!45] (0.28,-1.95) rectangle (3.12,-3.3);
\node[anchor=west, text=cBlue, font=\sffamily\ftiny\bfseries]
  at (0.38,-2.15) {\faCode\ per-step record};
\node[anchor=north west, align=left, font=\ttfamily\ftiny, text=cInk,
  inner sep=0pt] at (0.48,-2.4)
  {claim:\ \ \ \ \ \ $c_t$\\[1.2pt]
   depends\_on: $D_t$\\[1.2pt]
   rationale:\ \ $a_t$};

\node[rounded corners=6pt, fill=white, draw=cBlue!30, line width=0.5pt,
  inner xsep=4pt, inner ysep=2.5pt, text=cInk, font=\sffamily\ftiny]
  (inputs) at (1.7,-3.88)
  {\textcolor{cBlue}{\faIcon{file-alt}}\ problem $x$\ \ +\ \
   \textcolor{cViolet}{\faBan}\ $\mathcal{N}$};

\node[note] at (6.75,-0.72)
  {claims as nodes, declared dependencies as edges};

\foreach \i/\x in {1/4.4, 2/5.34, 3/6.28, 4/7.22, 5/8.16, 6/9.10}
  \coordinate (p\i) at (\x,-2.05);
\foreach \a/\b in {1/2, 2/3, 3/4, 4/5, 5/6}
  \draw[seq] (p\a) -- (p\b);

\node[stepnode] (d1) at (p1) {$d_1$};
\node[stepnode, draw=cRed, fill=cRed!8, line width=1pt] (d2) at (p2) {$d_2$};
\node[stepnode] (d3) at (p3) {$d_3$};
\node[stepnode, draw=cRed, fill=cRed!8, line width=1pt] (d4) at (p4) {$d_4$};
\node[stepnode] (d5) at (p5) {$d_5$};
\node[stepnode, draw=cSlate] (d6) at (p6) {$d_6$};

\draw[dep] (d1.north) to[bend left=50] (d3.north);
\draw[->, line width=1pt, draw=cBlue] (d2.north) to[bend left=50]
  node[pos=0.5, above=-0.5pt, text=cBlue, font=\sffamily\ftiny\bfseries]
  {depends on} (d4.north);
\draw[dep] (d4.north) to[bend left=50] (d6.north);

\node[status=cGreen] at (d1.north east) {\faCheck};
\node[status=cRed]   at (d2.north east) {\faBolt};
\node[status=cGreen] at (d3.north east) {\faCheck};
\node[status=cRed]   at (d4.north east) {\faBolt};
\node[status=cGreen] at (d5.north east) {\faCheck};
\node[status=cInk]   at (d6.north east) {\faTimes};

\node[card=cRed!45, inner sep=2.5pt, note, text=cInk, below=2.3mm of d2]
  (n2) {asserts\\$AB=AC$};
\node[card=cRed!45, inner sep=2.5pt, note, text=cInk, below=2.3mm of d4]
  (n4) {applies\\isosceles thm.};
\node[note, below=2.3mm of d6] (n6) {failure\\surfaces};
\draw[cRed!45, line width=0.5pt] (n2.north) -- (d2.south);
\draw[cRed!45, line width=0.5pt] (n4.north) -- (d4.south);

\node[note] at (6.75,-3.8)
  {\textcolor{cGreen}{\faCheck}\ valid\quad
   \textcolor{cRed}{\faBolt}\ implicated\quad
   \textcolor{cInk}{\faTimes}\ $V$ fails};

\node[bigicon=cRed] (ver) at (11.75,-1.25) {\faSearch};
\node[rotate=-12, draw=cRed, text=cRed, line width=0.8pt, rounded corners=1pt,
  fill=white, inner xsep=2pt, inner ysep=1pt,
  font=\sffamily\ftiny\bfseries] at (12.6,-0.95) {FAIL};
\node[text=cInk] at (11.75,-1.98) {\textbf{Process verifier} $V$};

\draw[card=cRed!55] (10.35,-2.3) rectangle (13.15,-3.4);
\node[anchor=west, text=cRed, font=\sffamily\ftiny\bfseries]
  at (10.45,-2.5) {\faBolt\ conflict $\kappa$};
\node[text=cInk, font=\sffamily\footnotesize] at (11.75,-2.85)
  {$C=\{d_2,d_4\}$};
\node[note] at (11.75,-3.18) {+ predicate $\phi$, reason $e$};

\node[note] at (11.75,-3.92)
  {\textcolor{cRed}{\faIcon{compress-arrows-alt}}\ minimize: mask a claim,\\
   re-check the failure};

\node[bigicon=cViolet, minimum size=8.6mm, font=\large] (mem)
  at (14.42,-1.2) {\faDatabase};
\node[anchor=west, align=left, text=cInk] at (14.9,-1.07)
  {\textbf{Memory} $\mathcal{N}$};
\node[anchor=west, note, align=left] at (14.9,-1.38)
  {persists across retries};

\node[card=cViolet!55, inner xsep=5pt, inner ysep=3pt, text=cInk,
  font=\sffamily\footnotesize] (ng) at (15.75,-1.98)
  {\textcolor{cViolet}{\faBan}\ \ $\neg(\bar c_2\wedge\bar c_4\mid\phi)$};

\node[anchor=west, text=cOrange, font=\sffamily\ftiny\bfseries]
  at (14.05,-2.62) {\faUndo\ backjump to $j=\max C$};

\foreach \i/\x in {1/14.3, 2/14.8, 3/15.3, 4/15.8, 5/16.7, 6/17.2}
  \coordinate (q\i) at (\x,-3.3);
\draw[seq] (q1) -- (q4);
\draw[seq, dashed] (q4) -- (q6);
\node[mini] at (q1) {$d_1$};
\node[mini, draw=cRed!70] at (q2) {$d_2$};
\node[mini] at (q3) {$d_3$};
\node[mini, draw=cOrange, fill=cOrange!12, line width=1pt] (m4) at (q4)
  {$d_4'$};
\node[mini, dashed, draw=cSlate!35, text=cSlate!45, fill=cSlate!5] at (q5)
  {$d_5$};
\node[mini, dashed, draw=cSlate!35, text=cSlate!45, fill=cSlate!5] (m6)
  at (q6) {$d_6$};
\node[text=cOrange, font=\scriptsize, rotate=-90, fill=cViolet!3,
  inner sep=0.5pt] at (16.25,-3.3) {\faCut};

\draw[->, line width=1.1pt, draw=cOrange] (m6.north) to[out=125, in=55,
  looseness=0.9] (m4.north);

\node[note] at (15.75,-3.98)
  {keep $d_1..d_3$, regenerate $d_4$;\\
   skip $d_5, d_6$ entirely};

\draw[->, line width=1pt, draw=cViolet!80, dashed, rounded corners=6pt]
  (15.75,-\H) -- (15.75,-4.85) -- (1.7,-4.85) -- (inputs.south);
\node[fill=white, rounded corners=3pt, inner sep=2pt, text=cViolet,
  font=\sffamily\ftiny\bfseries] at (8.7,-4.85)
  {\faRedo\ \ learned nogoods block semantically equivalent proposals in
   later generations};
\end{tikzpicture}}
\caption{\textbf{Overview of \method.} The failure surfaces at $d_6$, but
the verifier localizes its cause to the conflict $\{d_2,d_4\}$.  \method
stores the corresponding nogood, backjumps to $d_4$, and prunes the dashed
suffix; the nogood also conditions later proposals.}
\label{fig:framework}
\end{figure*}

Constraint solvers face the same problem.  Conflict-driven solvers
\citep{marques1999grasp,ginsberg1993dynamic} do not merely reject an
inconsistent assignment: they identify the earlier decisions that jointly
caused the inconsistency, record that combination as a learned constraint (a
\emph{nogood}), and jump back over every decision that did not contribute to
it.  Transferring this idea to natural-language reasoning raises three
obstacles.  Dependencies between reasoning steps are implicit, so it is not
obvious which earlier steps a failure depends on.  Reasoning states are
open-ended strings without canonical identity, so a nogood stored as an exact
string rarely recurs verbatim, while a loosely matched nogood may block valid
reasoning.  Finally, verifier explanations can be wrong, so the guarantees of
symbolic conflict analysis do not transfer automatically.  \method addresses
these obstacles with three interfaces.  First, every reasoning step is emitted
as a normalized claim together with explicit identifiers of the earlier steps
it relies on, and these declarations are audited before use.  Second, when
verification fails, a conflict extractor returns a minimized subset of prior
claims and, when available, a machine-checkable failure predicate.  Third, a
conservative semantic matcher applies a learned nogood only when each of its
claims is entailed in both directions by the current state, exact values
agree, and the predicate holds.  Given a conflict, the algorithm backjumps to
the newest implicated decision and keeps the nogood for the remainder of the
search, so that the same combination is not proposed again
(Figure~\ref{fig:framework}).

We evaluate the mechanism at two levels.  A controlled study on satisfiable
reasoning programs fixes the proposal order and varies only how far
dependencies reach.  In this setting, conflict-directed backjumping reduces
expanded decisions by up to 3.12$\times$, and the gap widens with dependency
span.  On four end-to-end benchmarks, \method reaches 63.8\% mean accuracy
compared with 63.4\% for chronological repair while generating 14.8\% fewer
tokens.  Its additional verifier and matching calls, however, make its total
equivalent compute 7.6\% higher at the reported operating point, and a
threshold sweep exposes the trade-off between semantic reuse and unsafe
pruning.

Our contributions are:

\begin{itemize}
    \item We formulate conflict-driven semantic backjumping for LLM reasoning,
    separating proposal, verification, conflict extraction, and safe semantic
    reuse.
    \item We provide an inference algorithm, correctness conditions, and a
    cost analysis showing when conflict learning dominates restart and
    chronological repair.
    \item We release a controlled benchmark generator that isolates non-local
    dependency conflicts.  Under matched proposal order, \method yields up to
    a 3.12$\times$ reduction in expanded decisions.
    \item We define a falsifiable end-to-end evaluation protocol that reports
    unsafe pruning, last-correct-path loss, and accuracy--compute trade-offs
    alongside accuracy.
\end{itemize}

\section{Related Work}

\paragraph{Structured reasoning and search.}
Chain-of-thought prompting elicits intermediate steps but leaves their
relations implicit \citep{wei2022chain,kojima2022large}.  Least-to-most
prompting, Selection-Inference, and Graph of Thoughts make this structure
explicit as subproblem sequences, fact selection, or thought graphs
\citep{zhou2023least,creswell2023selection,besta2024graph}.  SWAP plans over
an entailment graph that encodes dependencies between reasoning steps
\citep{xiong2025deliberate}.  MLR alternates between a high-level planner that
emits structured step descriptors and a low-level executor
\citep{xiong2026enhancing}.  Other methods spend test-time compute on search:
self-consistency marginalizes over sampled paths \citep{wang2023self}, Tree of
Thoughts, RAP, and LATS search over intermediate states
\citep{yao2023tree,hao2023reasoning,zhou2024language}, and the payoff depends
strongly on how this compute is allocated \citep{snell2024scaling}.  These
methods use structure and search to guide \emph{forward} generation, and their
repair is chronological or driven by scalar values.  \method uses dependency
structure in the \emph{backward} direction, attributing a failure to the
decisions that caused it.  It is orthogonal to the proposal distribution and
can wrap any of these generators.

\paragraph{Verification and feedback.}
Outcome verifiers rank complete solutions \citep{cobbe2021training}, and
process reward models score intermediate steps
\citep{uesato2022solving,lightman2023verify,wang2024math}.  Search algorithms
mostly consume these outputs as scalar rewards or accept/reject signals.  A
process reward model can locate the first step it judges incorrect, but that
is where an error becomes visible, not necessarily where it originates.
Reflexion and Self-Refine feed critiques back to the generator
\citep{shinn2023reflexion,madaan2023self}, yet models often fail to correct
their own reasoning without external feedback \citep{huang2024large}.
Program- and solver-aided reasoning delegates computation to an interpreter or
a symbolic solver \citep{gao2023pal,pan2023logic}.  \method requires richer
feedback than a score: a set of causally implicated decisions, produced by
symbolic tools, an attributing process reward model, or an LLM critic that
cites step identifiers.  It turns this feedback into nogoods that are checked
mechanically, rather than into free-form text the generator may ignore.

\paragraph{Conflict-directed search.}
Dependency-directed backtracking \citep{stallman1977forward} and truth
maintenance systems \citep{doyle1979truth} record why each belief holds and
retract only the beliefs involved in a contradiction.  In constraint
satisfaction, backjumping returns to the most recent decision in the conflict,
and learning stores the conflict as a new constraint
\citep{dechter1990enhancement,prosser1993hybrid,ginsberg1993dynamic}.
Conflict-driven clause learning made learned nogoods the core of modern SAT
solvers \citep{marques1999grasp,moskewicz2001chaff}.  \method transfers
backjumping and learning to reasoning traces.  Natural-language states,
unlike Boolean variables, lack canonical identity.  Our semantic nogoods
therefore use conservative entailment rather than exact equality and expose an
explicit unsafe-pruning metric.

\section{Preliminaries}

Given problem $x$, a generator constructs a trace
$\tau=(d_1,\ldots,d_T)$ of decisions.  A decision is
\[
d_t=(c_t, D_t, a_t),
\]
where $c_t$ is a normalized claim, $D_t\subseteq\{1,\ldots,t-1\}$ contains
its declared dependencies, and $a_t$ is the free-form rationale.  The
generator samples $d_t\sim p_\theta(\cdot\mid x,\tau_{<t},\mathcal{N})$, where
$\mathcal{N}$ is the set of active nogoods.  A trace is \emph{complete} when
its last decision commits to a final answer $\hat y$.

A verifier $V(x,\tau)$ returns either \textsc{pass} or a conflict
$\kappa=(C_\kappa,\phi_\kappa,e_\kappa)$.  Here $C_\kappa$ is a set of
decision identifiers, $\phi_\kappa$ is an optional executable predicate, and
$e_\kappa$ is a natural-language explanation.  The conflict is
\emph{sound} if no successful continuation can retain all claims indexed by
$C_\kappa$ under the failure condition $\phi_\kappa$.  Soundness does not
require minimality: if the failure is genuine, the full prefix is a sound but
uninformative conflict.

A semantic matcher $M(c,c')\in[0,1]$ estimates whether claim $c'$ entails
claim $c$; we write
$M_{\leftrightarrow}(c,c')=\min\{M(c,c'),M(c',c)\}$ for bidirectional
entailment.  A nogood $g$ stores one normalized claim per member of a conflict
together with its predicate.  It matches a partial trace $\tau$ when every
stored claim $\bar c_i$ has a counterpart $c_t$ in $\tau$ with
$M_{\leftrightarrow}(\bar c_i,c_t)\geq\gamma$, any machine-readable values of
the two claims are identical, and the predicate holds on $\tau$.  Matched
nogoods are passed to the generator as forbidden combinations and checked
before verifier calls.

We optimize answer utility under a test-time budget:
\[
\begin{aligned}
\max_{\mathcal{A}}\;&\Pr[\hat y=y^\star] \\
\text{s.t.}\;&C_{\mathrm{tok}}+\lambda_V C_V+\lambda_M C_M\leq B,
\end{aligned}
\]
where $C_{\mathrm{tok}}$ counts generated tokens, including those in discarded
branches, $C_V$ and $C_M$ count verifier and matcher tokens, and $\lambda_V$
and $\lambda_M$ convert them into generator-equivalent tokens.  This
accounting is important because a method can save generated tokens while
overspending on verification.

\section{\method}

\subsection{Dependency-aware generation}

After each free-form rationale $a_t$, the model emits a compact JSON-like
record \texttt{\{claim, depends\_on, answer\_state\}}.  The \texttt{claim}
field is a single declarative proposition that is normalized into $c_t$,
\texttt{depends\_on} lists the identifiers of the earlier steps in $D_t$, and
\texttt{answer\_state} records whether the step commits to a final answer,
which determines when a trace is complete.  Normalization is deterministic,
so that no additional model can change a claim's meaning.  It canonicalizes
numbers, units, equations, and option labels, preserves negation,
quantifiers, modality, and entity identifiers, and never paraphrases;
Appendix~\ref{app:normalization} gives the full procedure and the record
prompt.
Declared dependencies are not trusted blindly, because an omitted edge is the
most damaging error the generator can make: if a cause is missing from the
dependency graph, conflict analysis can exclude it, and the backjump may then
retain the faulty decision.  We therefore audit dependencies in two passes.  A
static pass adds an edge whenever a claim reuses a quantity introduced by an
earlier claim, and a critic pass may add dependencies that the generator
omitted.  Both passes only add edges.  The audit can therefore make conflicts
larger and backjumps shorter, but it cannot hide a declared cause.
Section~\ref{sec:ablation} shows that removing it raises
last-correct-path loss from 0.5 to 1.7 points.  The transitive dependency
graph is maintained incrementally as steps are appended and truncated.
Free-form rationales remain available to the next generation step; only
claims and edges are used for search control.

\subsection{Conflict extraction and minimization}

When $V$ rejects a trace, an extractor first proposes an initial set
$C^{(0)}$ of implicated steps.  With a symbolic checker, $C^{(0)}$ consists of
the steps whose claims enter the failing check.  With a learned verifier, the
verifier is asked to cite step identifiers and, where possible, to state the
failure as a predicate $\phi_\kappa$ that a tool can re-evaluate, such as a
numeric equality.  An initial set can be larger than necessary, and a large
conflict yields a short backjump and a nogood too specific to recur.  \method
therefore performs deletion-based minimization: it masks one implicated claim
at a time, re-queries the verifier, and drops the claim from the conflict if
the same failure remains.  For tool-verifiable domains, this query is exact.
Two failures count as the same when their failure codes and normalized
predicate hashes agree.  Claims are masked from newest to oldest by step
identifier, and each successful deletion continues from the updated conflict.
The query cap (six in our experiments) is therefore spent first on the newer
claims, whose removal is most likely to lengthen the backjump.  For learned
verifiers, confidence is the calibrated probability of the first answer token
when the verifier is asked whether the failure is unchanged.  If it falls
below $\eta=0.90$, the claim is kept and minimization stops.  Calibration is
fitted on the development split and frozen before any test run.
The resulting set need not be globally minimal.  It only needs to remain
sound, and every removed claim lengthens the backjump or makes the nogood
easier to reuse.  After minimization, the conflict is closed over the
dependency graph only when the failure predicate requires it, i.e., when
$\phi_\kappa$ refers to a quantity determined by ancestors of an implicated
step.  This avoids the common but overly conservative choice of blaming the
entire prefix.  In Figure~\ref{fig:framework}, the failure surfaces at $d_6$,
but the minimized conflict $\{d_2,d_4\}$ excludes $d_1$, $d_3$, $d_5$, and
$d_6$.

\subsection{Semantic nogood learning}

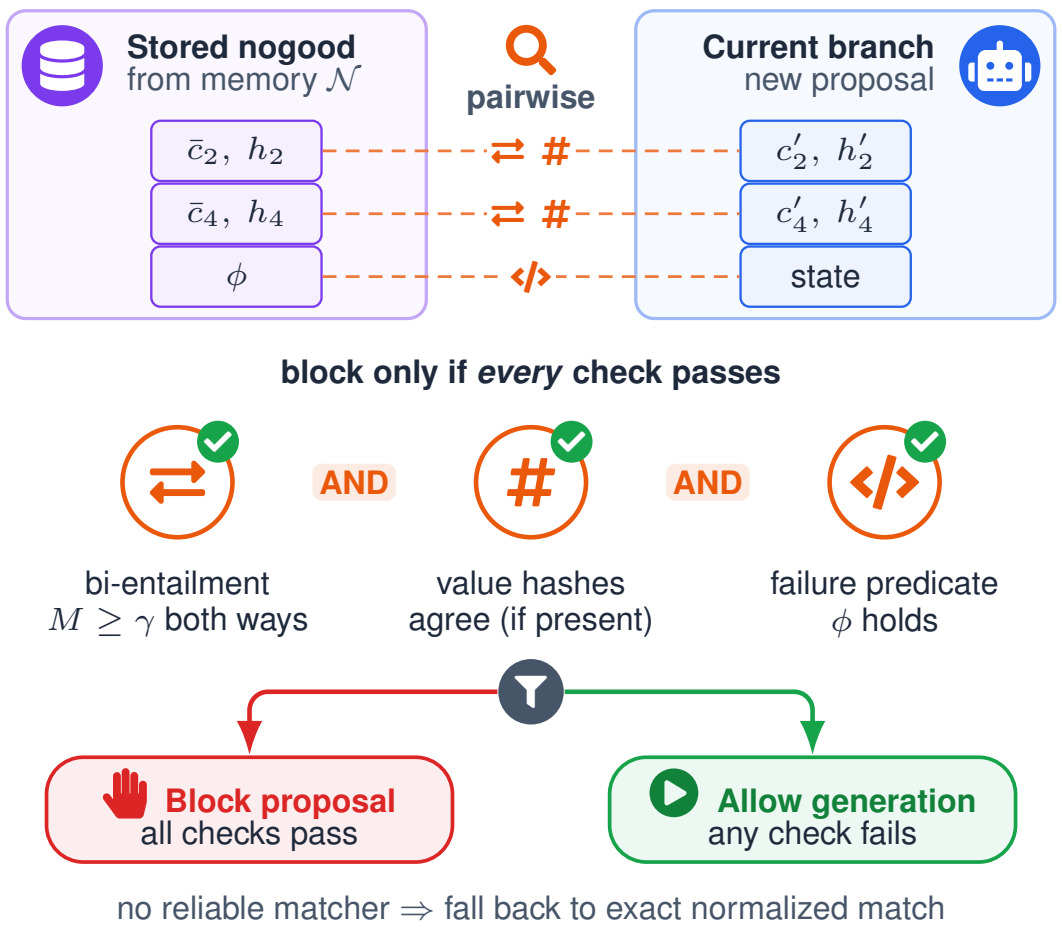
\begin{figure}[t]
\centering
\resizebox{\columnwidth}{!}{
\definecolor{cBlue}{HTML}{2563EB}
\definecolor{cSlate}{HTML}{475569}
\definecolor{cRed}{HTML}{DC2626}
\definecolor{cViolet}{HTML}{7C3AED}
\definecolor{cOrange}{HTML}{EA580C}
\definecolor{cGreen}{HTML}{16A34A}
\definecolor{cInk}{HTML}{1E293B}
\def\ftiny{\fontsize{7}{8}\selectfont}
\begin{tikzpicture}[
  font=\sffamily\scriptsize,
  >=Latex,
  icon/.style={circle, fill=#1, text=white, inner sep=0pt,
    minimum size=6.2mm, font=\normalsize},
  chip/.style={rounded corners=2pt, draw=#1, fill=#1!8, line width=0.5pt,
    minimum width=13mm, minimum height=4.6mm, inner sep=1pt,
    font=\sffamily\scriptsize, text=cInk},
  gate/.style={circle, fill=white, draw=cOrange, line width=1pt,
    text=cOrange, inner sep=0pt, minimum size=8.4mm, font=\large},
  tick/.style={circle, fill=cGreen, text=white, inner sep=0pt,
    minimum size=3.2mm, font=\tiny},
  glabel/.style={align=center, text=cInk, font=\sffamily\ftiny},
  pair/.style={densely dashed, line width=0.6pt, draw=cOrange!80},
  outcome/.style={rounded corners=8pt, line width=0.8pt,
    minimum width=31mm, minimum height=8mm, align=center, inner sep=2pt},
]
\draw[rounded corners=4pt, draw=cViolet!45, fill=cViolet!4, line width=0.7pt]
  (0,0) rectangle (3.2,-2.35);
\draw[rounded corners=4pt, draw=cBlue!45, fill=cBlue!4, line width=0.7pt]
  (4.8,0) rectangle (8.0,-2.35);

\node[icon=cViolet] at (0.42,-0.42) {\faDatabase};
\node[anchor=west, align=left, text=cInk] at (0.78,-0.42)
  {\textbf{Stored nogood}\\[-1pt]{\ftiny\textcolor{cSlate}{from memory $\mathcal{N}$}}};
\node[icon=cBlue] at (7.58,-0.42) {\faRobot};
\node[anchor=east, align=right, text=cInk] at (7.22,-0.42)
  {\textbf{Current branch}\\[-1pt]{\ftiny\textcolor{cSlate}{new proposal}}};

\foreach \r/\y in {1/-1.07, 2/-1.55, 3/-2.03} {
  \coordinate (L\r) at (1.75,\y);
  \coordinate (R\r) at (6.25,\y);
}
\node[chip=cViolet] (s1) at (L1) {$\bar c_2,\ h_2$};
\node[chip=cViolet] (s2) at (L2) {$\bar c_4,\ h_4$};
\node[chip=cViolet] (s3) at (L3) {$\phi$};
\node[chip=cBlue]   (c1) at (R1) {$c'_2,\ h'_2$};
\node[chip=cBlue]   (c2) at (R2) {$c'_4,\ h'_4$};
\node[chip=cBlue]   (c3) at (R3) {state};

\draw[pair] (s1) -- node[fill=white, inner sep=1pt, text=cOrange,
  font=\sffamily\ftiny] {\faIcon{exchange-alt}\ \ \faHashtag} (c1);
\draw[pair] (s2) -- node[fill=white, inner sep=1pt, text=cOrange,
  font=\sffamily\ftiny] {\faIcon{exchange-alt}\ \ \faHashtag} (c2);
\draw[pair] (s3) -- node[fill=white, inner sep=1pt, text=cOrange,
  font=\sffamily\ftiny] {\faCode} (c3);

\node[text=cOrange, font=\normalsize] at (4.0,-0.3) {\faSearch};
\node[text=cSlate, font=\sffamily\ftiny\bfseries, align=center]
  at (4.0,-0.68) {pairwise};

\node[text=cInk, font=\sffamily\ftiny\bfseries] at (4.0,-2.78)
  {block only if \emph{every} check passes};

\node[gate] (g1) at (1.3,-3.6) {\faIcon{exchange-alt}};
\node[gate] (g2) at (4.0,-3.6) {\faHashtag};
\node[gate] (g3) at (6.7,-3.6) {\faCode};
\foreach \g in {g1,g2,g3}
  \node[tick] at (\g.north east) {\faCheck};
\foreach \x in {2.65, 5.35}
  \node[rounded corners=2pt, fill=cOrange!12, text=cOrange, inner sep=1.5pt,
    font=\sffamily\ftiny\bfseries] at (\x,-3.6) {AND};

\node[glabel, below=1mm of g1] {bi-entailment\\$M\geq\gamma$ both ways};
\node[glabel, below=1mm of g2] {value hashes\\agree (if present)};
\node[glabel, below=1mm of g3] {failure predicate\\$\phi$ holds};

\node[circle, fill=cSlate, text=white, inner sep=0pt, minimum size=5mm,
  font=\scriptsize] (split) at (4.0,-5.2) {\faFilter};
\node[outcome, draw=cRed, fill=cRed!8, text=cRed] (block) at (1.85,-6.1)
  {{\normalsize\faHandPaper}\ \ \textbf{Block proposal}\\[-1pt]
   {\ftiny\textcolor{cInk}{all checks pass}}};
\node[outcome, draw=cGreen, fill=cGreen!8, text=cGreen!80!black] (allow)
  at (6.15,-6.1)
  {{\normalsize\faPlayCircle}\ \ \textbf{Allow generation}\\[-1pt]
   {\ftiny\textcolor{cInk}{any check fails}}};

\draw[->, line width=1pt, draw=cRed, rounded corners=4pt]
  (split.west) -| (block.north);
\draw[->, line width=1pt, draw=cGreen, rounded corners=4pt]
  (split.east) -| (allow.north);
\node[text=cSlate, font=\sffamily\ftiny, align=center] at (4.0,-6.85)
  {no reliable matcher $\Rightarrow$ fall back to exact normalized match};
\end{tikzpicture}}
\caption{\textbf{Conservative semantic nogood matching.} A proposal is blocked
only when proposition entailment, exact value constraints, and the stored
failure predicate all agree.}
\label{fig:nogood-match}
\end{figure}

An exact-string ban is too brittle: a regenerated proof can escape it by
restating the faulty assertion $AB=AC$ as ``triangle $ABC$ is isosceles with
apex $A$.''  Unrestricted paraphrase matching has the opposite failure: it
can block a claim that merely looks similar, such as $AB=AC$ for a different
triangle, and thereby prune valid reasoning.  We store each conflict as
\[
g=\{(\bar c_i,h_i)\}_{i\in C_\kappa},\ \phi_\kappa,
\]
where $\bar c_i$ is a normalized proposition and $h_i$ is a hash of any
machine-readable value it asserts, such as a number, an equation, or a
selected option.  A nogood matches only if hashes agree when present, the
predicate holds, and bidirectional entailment exceeds $\gamma$ for every
stored claim.  If these conditions are unavailable, \method falls back to
exact normalized matching, which compares SHA-256 keys of the canonical
claim structures (Appendix~\ref{app:normalization}).  Figure~\ref{fig:nogood-match} makes the
conservative matching gate explicit.

Bidirectional entailment is stricter than soundness requires.  If a current
claim entails a stored claim, the current trace already contains the stored
proposition and inherits the conflict, so one-directional entailment would
suffice with a perfect matcher.  Requiring entailment in both directions
restricts matches to near-paraphrases.  This trades some reuse for robustness
to matcher errors, and the threshold $\gamma$ controls the trade-off
(Section~\ref{sec:main-results}).  Value hashes guard against claims that read
as paraphrases but differ in a single number, a case in which learned
entailment scores can be unreliable.  Learned nogoods can be used twice: they can
be rendered into the generator prompt as forbidden combinations, which steers
proposals away from them, and every new proposal is checked against them
before it is appended, which is cheaper than a verifier call.  Our
experiments use only the second mechanism, so that all methods see identical
proposals (Section~\ref{sec:protocol}).

\subsection{Non-chronological backjumping}

Let $j=\max C_\kappa$ be the newest implicated decision.  Decisions after
$j$ are discarded; decisions before $j$ are retained.  The proposal at $j$
is regenerated conditioned on the learned nogood.  Because every other member
of $C_\kappa$ remains in the prefix, the nogood forces the new $d_j$ to differ
semantically from the rejected one, so the same conflict cannot recur at this
position.  If every admissible proposal at $j$ fails, the conflicts that
eliminated them are merged, $j$ is removed from the merged set, and search
backjumps to its newest remaining member.  More generally, if a conflict
returned from a deeper level does not contain the current decision, it is
propagated to the parent, causing a backjump over that level.

In the example of Figure~\ref{fig:framework}, chronological repair would first
resample $d_6$, then $d_5$, and so on.  Every such retry keeps the faulty pair
$\{d_2,d_4\}$ and therefore fails again.  \method instead discards $d_4$
through $d_6$, keeps $d_1$ through $d_3$, and regenerates $d_4$ under the
nogood $\neg(\bar c_2\wedge\bar c_4\mid\phi)$.  Because the nogood persists,
any later branch that re-derives an equivalent of $d_4$ on top of $d_2$ is
blocked before it reaches the verifier.  Algorithm~\ref{alg:semcdcl} gives the
core loop.  For clarity, it verifies after every decision.  In our experiments,
$V$ runs every three decisions and at trace completion
(Section~\ref{sec:protocol}), and a conflict detected at a later check is
handled identically.

\begin{algorithm}[t]
\small
\caption{\method inference}
\label{alg:semcdcl}
\begin{algorithmic}[1]
\Require problem $x$, generator $G$, verifier $V$, budget $B$
\State $\tau\gets[\,]$; $\mathcal{N}\gets\varnothing$
\While{budget remains}
    \State $d\gets G(x,\tau,\mathcal{N})$
    \If{$d$ matches any $g\in\mathcal{N}$}
        \State block $d$ and continue
    \EndIf
    \State append $d$ to $\tau$
    \State $r\gets V(x,\tau)$
    \If{$r=\textsc{pass}$ and $\tau$ is complete}
        \State \Return answer$(\tau)$
    \ElsIf{$r$ is a conflict}
        \State $C\gets\Call{MinimizeConflict}{r,\tau,V}$
        \State $g\gets\Call{GeneralizeConservatively}{C,r}$
        \State $\mathcal{N}\gets\mathcal{N}\cup\{g\}$
        \State $j\gets\max C$ \Comment{backjump target}
        \State $\tau\gets\tau_{<j}$; block conflicting choice at $j$
    \EndIf
\EndWhile
\State \Return best verified answer, or \textsc{fail}
\end{algorithmic}
\end{algorithm}

\section{Analysis}

\paragraph{Safe pruning.}
Assume (i) conflict extraction is sound, (ii) the semantic matcher has no
false-positive entailments at threshold $\gamma$, and (iii) a nogood predicate
is evaluated correctly.  Then pruning a matched nogood cannot remove a
successful continuation.  By (ii), every stored claim is entailed by a claim
in the current trace, so any continuation of that trace retains the
propositions indexed by $C_\kappa$.  By (iii), the failure condition
$\phi_\kappa$ holds, and by (i), no successful continuation can retain these
propositions under $\phi_\kappa$.  The argument uses only the direction in
which current claims entail stored claims; the reverse direction adds a
safety margin for imperfect matchers.

\paragraph{Relative completeness.}
Consider a finite abstract decision space in which the generator eventually
enumerates every unblocked decision, verification terminates, and learned
nogoods are safe.  If a valid trace exists, \method finds one before exhausting
the space.  Backjumping changes enumeration order, while safe nogoods remove
only prefixes with no valid continuation.  A backjump skips a level only when
that level does not appear in the conflict, so every alternative at the
skipped level would fail with the same retained causes.

\paragraph{Search cost.}
Suppose a conflict discovered at depth $t$ has newest cause $j<t$.  A
chronological method may explore $\prod_{k=j+1}^{t} b_k$ suffix combinations
before revising $j$, where $b_k$ is the effective branching factor.  With
$b_k=2$ and $t-j=10$, for instance, this is up to $2^{10}=1{,}024$ suffixes.
\method discards that suffix after one extracted conflict.  Its added cost is
conflict minimization, bounded by the query cap, and semantic matching, which
grows with the number of stored nogoods and the trace length.  When conflicts
are local ($j=t-1$), both strategies revise the same step and \method only
adds overhead.  It is therefore most useful when dependencies are long-range,
suffix branching is large, and verifier attribution is substantially cheaper
than suffix regeneration.

These guarantees are conditional.  Learned verifiers can produce unsound
conflicts, and semantic entailment can overgeneralize.  We consequently treat
unsafe-pruning rate as a first-class empirical quantity rather than assuming
the symbolic guarantees transfer unchanged.

\section{Experiments}
\label{sec:experiments}

We evaluate \method at two levels.  Section~\ref{sec:controlled} isolates the
search mechanism in a controlled setting with exact conflicts, and
Sections~\ref{sec:protocol}--\ref{sec:ablation} evaluate the full method with
language models on four reasoning benchmarks.

\subsection{Controlled Search Study}
\label{sec:controlled}

\paragraph{Setup.}

We first test the search mechanism independently of model quality.  Each
instance is a satisfiable reasoning program with 24 binary decisions, assigned
in a fixed order as in a reasoning trace, and 72 ternary nogoods.  Each nogood
forbids one joint assignment of three decisions.  Its newest decision is drawn
uniformly, and the other two are drawn from the $s$ decisions that precede it,
so $s$ is the maximum dependency span.  A hidden witness assignment is sampled
first, and no nogood forbids it, which guarantees solvability.  Both solvers
assign decisions in the same order and try values in the same order.  This
proposal order places the incorrect value first with probability 0.78, which
mimics a generator that is often wrong at individual steps.

We compare chronological depth-first repair with exact conflict-directed
backjumping.  After a violation, chronological repair tries the next value of
the newest decision and otherwise backtracks one level.  Backjumping takes the
decisions of the violated nogood as the conflict and, when a level is
exhausted, returns to the newest decision in the accumulated conflict.  It
skips every level that does not contribute.  Because violations are detected
exactly and attributed to the correct decisions, this setting corresponds to
a sound, minimal conflict extractor and an exact matcher.  We report expanded
decisions, i.e., tentative value assignments, and detected conflicts.  Results
average 200 generated instances for each span
$s\in\{3,6,9,12,18,23\}$ with seed 17; $s=23$ removes the window restriction.
This experiment does \emph{not} establish end-to-end LLM accuracy; it isolates
the benefit available from non-local conflict information.

\begin{table}[t]
\centering
\small
\begin{tabular}{rrrr}
\toprule
Span & Chronological & \method & Reduction \\
\midrule
3  & 59.6  & 56.7 & 1.05$\times$ \\
6  & 72.1  & 60.4 & 1.19$\times$ \\
9  & 95.6  & 66.6 & 1.44$\times$ \\
12 & 139.4 & 70.9 & 1.97$\times$ \\
18 & 239.1 & 78.7 & 3.04$\times$ \\
23 & 259.0 & 83.1 & 3.12$\times$ \\
\bottomrule
\end{tabular}
\caption{Mean expanded decisions in the controlled study.  Proposal order is
matched between methods.}
\label{tab:controlled}
\end{table}

\begin{figure}[t]
\centering
\includegraphics[width=\columnwidth]{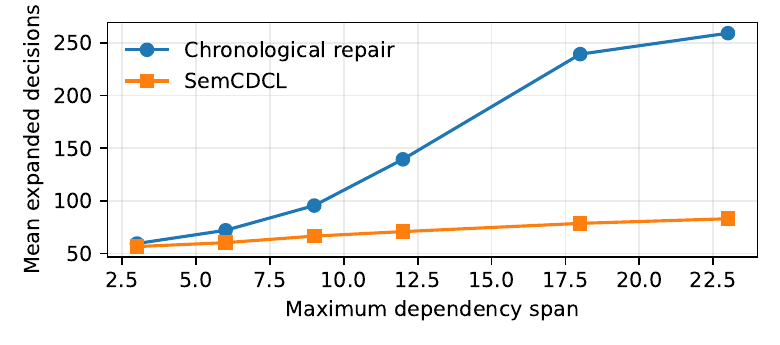}
\caption{Conflict-directed backjumping becomes more valuable as dependencies
span a longer portion of the reasoning trace.}
\label{fig:controlled}
\end{figure}

\paragraph{Results.}

Table~\ref{tab:controlled} and Figure~\ref{fig:controlled} show a monotonic
separation as dependency span increases.  At span 3, most conflicts are local,
so \method provides only a 5\% reduction.  As the span grows, the expansions of
chronological repair increase 4.3$\times$, from 59.6 to 259.0, while those of
\method increase only 1.5$\times$, from 56.7 to 83.1.  At span 23, \method also
detects 28.3 conflicts per instance versus 122.0, and it performs 17.0
backjumps per instance that skip 2.7 levels on average.  Both curves flatten
between spans 18 and 23, likely because the window then already covers most
of the preceding decisions.  These results support the proposed mechanism: backjumping is
useful precisely when the step that reveals an error is far from the decision
that caused it.

\begin{table}[t]
\centering
\scriptsize
\setlength{\tabcolsep}{2pt}
\begin{tabular}{@{}lrrrrrr@{}}
\toprule
Method & GSM8K & \shortstack[r]{MATH-\\500} & GPQA & BBH & Mean
& \shortstack[r]{Tokens\\(k)} \\
\midrule
Greedy CoT               & 78.4 & 42.6 & 34.1 & 66.3 & 55.4 & 1.02 \\
Self-consistency@16      & 84.0 & 49.0 & 38.2 & 70.1 & 60.3 & 15.08 \\
Best-of-16 + verifier    & 85.1 & 51.0 & 39.7 & 71.1 & 61.7 & 15.88 \\
Tree of Thoughts         & 84.8 & 52.0 & 40.5 & 72.0 & 62.3 & 11.73 \\
Chronological repair     & 85.9 & 53.8 & 41.0 & 72.7 & 63.4 & 9.15 \\
\method                  & 86.2 & 54.9 & 40.7 & 73.5 & 63.8 & 7.80 \\
\midrule
Oracle lattice reachability & 90.8 & 67.2 & 51.4 & 80.5 & 72.5 & --- \\
\bottomrule
\end{tabular}
\caption{Benchmark accuracy (\%) and mean generated tokens per problem
in thousands. The mean accuracy weights the four benchmarks equally. The oracle
row reports lattice reachability. A dash indicates an unreported token count.}
\label{tab:end-to-end-main}
\end{table}

\begin{figure*}[t]
\centering
\includegraphics[width=0.8\textwidth]{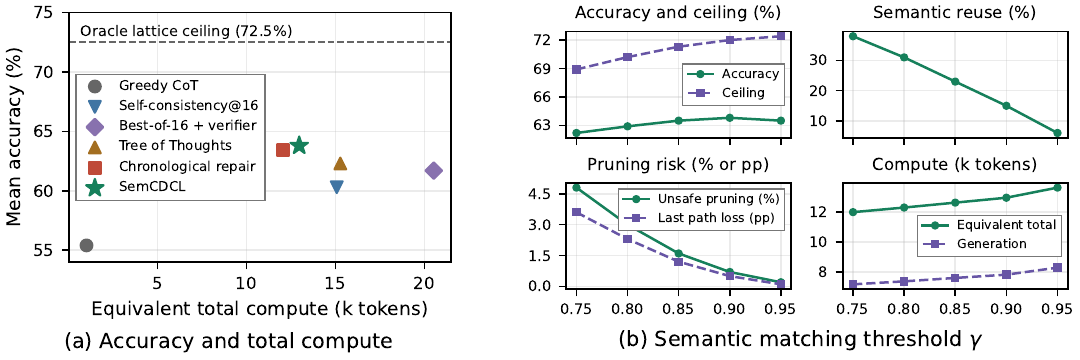}
\caption{Mean accuracy versus equivalent total compute (left) and the effect
of the semantic matching threshold $\gamma$ (right). The horizontal dashed
line marks the oracle lattice ceiling. In the sweep, ceiling denotes
post-pruning reachability, and last-path loss is in percentage points.}
\label{fig:end-to-end}
\end{figure*}

\subsection{End-to-End Setup}
\label{sec:protocol}

\paragraph{Tasks.}
The benchmark suite contains GSM8K \citep{cobbe2021training}, MATH-500 sampled from
MATH \citep{hendrycks2021math}, GPQA Diamond \citep{rein2024gpqa}, and
BIG-Bench Hard \citep{suzgun2023challenging}.  Exact-match grading is used for
short answers; mathematical answers are normalized before comparison.

\paragraph{Models and decoding.}
The generator is Llama-3.1-8B-Instruct \citep{grattafiori2024llama}.  The
verifier is a separately prompted Qwen2.5-7B-Instruct
\citep{yang2024qwen25}, which also serves as the semantic matcher with
temperature 0.  Generation uses temperature 0.7,
top-$p=0.95$, a 4,096-token context budget, and at most 16 candidate
continuations per problem.  The verifier runs every three decisions and at
trace completion.  Conflict minimization is capped at six masked-verification
queries.  Semantic nogoods require bidirectional entailment above
$\gamma=0.90$; machine-readable values must also match exactly.

\paragraph{Baselines and accounting.}
We compare greedy chain-of-thought, self-consistency with 16 samples,
best-of-16 with an outcome verifier, Tree of Thoughts, and chronological step
repair.  Chronological repair uses the same generator and verifier
checkpoints, structured-record prompt, normalization procedure, dependency
audit, decoding parameters, verification schedule, and token budget as
\method.  It differs only in the repair policy: after a rejection it revises
the most recent decision and stores no nogoods, so it performs neither
conflict minimization nor semantic matching.  Tree of Thoughts runs
breadth-first search over the same structured decisions, with branching
factor 2, beam width 4, and the same verifier scoring partial traces
(Appendix~\ref{app:baselines}).  Prompts, proposal distributions, and
maximum generated tokens are shared whenever applicable.
Generated tokens include discarded branches.  We report generation,
verification, and matching token counts separately.  Total compute expresses
their combined cost in generator-equivalent tokens, weighting verifier tokens
by $\lambda_V=0.25$ and matching tokens by $\lambda_M=0.1$.

\paragraph{Candidate lattice.}
To compare repair policies on identical proposals, all methods traverse the
same pre-generated candidate DAG for each problem, with two seeded successors
per prefix, depth at most 16, and at most 256 nodes or 16 terminal traces.
Generation prompts never contain nogoods, which only filter nodes during
search, and each method pays only for the nodes it visits
(Appendix~\ref{app:metrics}).

\paragraph{Metrics.}
Besides accuracy, we report quantities that expose what pruning costs;
Appendix~\ref{app:metrics} gives formal definitions.  \emph{Oracle lattice
reachability} is the percentage of problems whose lattice contains a correct
terminal trace, which bounds the accuracy of any method that traverses it.
The \emph{post-pruning ceiling} is the percentage of problems that retain a
correct terminal trace whose path avoids every node pruned by the method, and
\emph{last-correct-path loss} is the difference between the two, in
percentage points.  \emph{Unsafe pruning} is the percentage of unique pruned
nodes whose subtree contains a correct terminal trace.  \emph{Semantic reuse}
is the percentage of pruning block events in which at least one claim fails
exact matching but passes bidirectional entailment.  The
\emph{repeated-conflict rate} is the percentage of conflict extractions whose
minimized conflict signature has already occurred on the same problem.

\subsection{Main Results}
\label{sec:main-results}

In Table~\ref{tab:end-to-end-main}, \method averages 63.8\% accuracy
with 7.80k generated tokens per problem.  Compared with chronological repair,
it gains 0.4 percentage points on the reported mean and uses 14.8\% fewer
generated tokens.  The gain is largest on MATH-500 (+1.1) and BBH (+0.8),
small on GSM8K (+0.3), and negative on GPQA, where accuracy is 0.3 points
lower.  Compared with self-consistency, \method gains 3.5 points and uses
48.3\% fewer generated tokens.  Oracle lattice reachability averages 72.5\%,
so all methods remain 8.7 or more points below what the explored candidate
space supports, which suggests that verification and selection, rather than
proposal coverage, limit the remaining accuracy.

Figure~\ref{fig:end-to-end} accounts for verification and matching costs.
\method uses 12.97k equivalent tokens per problem versus 12.05k for
chronological repair at the operating points in Table~\ref{tab:end-to-end-main}.
The difference comes from verification.  Verifier tokens rise from 11.6k to
19.4k per problem, mainly because of conflict minimization
(Section~\ref{sec:ablation}), and nogood matching adds a further 3.2k.  After
weighting, these costs outweigh the 1.35k generated tokens that \method
saves.
In the threshold sweep, $\gamma=0.90$ gives the highest mean accuracy (63.8\%),
with 15\% semantic reuse, 0.7\% unsafe pruning, and a 72.0\% post-pruning
ceiling.  From $\gamma=0.75$ to $0.95$, unsafe pruning falls from 4.8\% to
0.2\%, while semantic reuse falls from 38\% to 6\% and equivalent total
compute rises from 12.00k to 13.65k tokens.  Both ends of the sweep lose
accuracy for different reasons.  At $\gamma=0.75$, unsafe pruning removes the
last correct path on 3.6\% of problems and lowers the ceiling to 68.9\%.  At
$\gamma=0.95$, nogoods rarely transfer to paraphrases, so the search
regenerates more and accuracy drops to 63.5\%.

\subsection{Ablation Study}
\label{sec:ablation}

\begin{table}[t]
\centering
\scriptsize
\setlength{\tabcolsep}{2pt}
\begin{tabular}{@{}lrrrrrr@{}}
\toprule
Variant & \shortstack[r]{Acc.\\(\%)} & \shortstack[r]{Gen.\\(k)}
& \shortstack[r]{Total\\(k)} & \shortstack[r]{Repeat\\(\%)}
& \shortstack[r]{Path loss\\(pp)} & \shortstack[r]{Ceiling\\(\%)} \\
\midrule
\method                     & 63.8 & 7.80 & 12.97 & 9.3  & 0.5 & 72.0 \\
$-$ semantic matching       & 63.5 & 8.55 & 13.10 & 13.1 & 0.1 & 72.4 \\
$-$ conflict minimization   & 63.0 & 7.95 & 10.85 & 14.2 & 0.3 & 72.2 \\
Chronological backtracking  & 63.4 & 9.15 & 12.05 & 18.7 & 0.5 & 72.0 \\
$-$ dependency audit        & 62.6 & 8.05 & 13.05 & 13.6 & 1.7 & 70.8 \\
$-$ nogood persistence      & 63.0 & 8.85 & 13.75 & 22.0 & 0.1 & 72.4 \\
\bottomrule
\end{tabular}
\caption{Ablation results. Gen.\ and Total denote generated and
generator-equivalent tokens in thousands. Repeat is the repeated-conflict
rate. Path loss is the loss of the last correct path in percentage points
and Ceiling is post-pruning reachability.}
\label{tab:ablation}
\end{table}

Table~\ref{tab:ablation} removes one component at a time; the chronological
backtracking row is the chronological repair baseline of
Table~\ref{tab:end-to-end-main}.  Removing nogood persistence raises the
repeated-conflict rate from 9.3\% to 22.0\%, close to the 18.7\% of
chronological backtracking, and yields the highest total compute (13.75k
equivalent tokens), consistent with the search rediscovering and
re-minimizing the same conflicts.  Restricting nogoods to exact matches raises the
repeated-conflict rate to 13.1\% and generated tokens to 8.55k.  It is the
safest variant (0.1 points of last-correct-path loss) but loses 0.3 points of
accuracy.  Removing conflict minimization reduces total compute from 12.97k to
10.85k equivalent tokens, since fewer verifier queries are issued, but lowers
mean accuracy from 63.8\% to 63.0\% and raises the repeated-conflict rate to
14.2\%.  Removing the dependency audit has the largest effect on safety: it
raises last-correct-path loss from 0.5 to 1.7 percentage points, lowers the
post-pruning ceiling from 72.0\% to 70.8\%, and gives the lowest accuracy of
all variants (62.6\%).  Each component therefore addresses a distinct failure
mode: persistence prevents rediscovery, semantic matching enables reuse,
minimization sharpens conflicts, and the audit keeps conflicts sound.

\section{Conclusion}

LLM reasoning search currently spends most verifier feedback on ranking.
\method instead converts failures into persistent search constraints.  By
tracking dependencies, learning semantic nogoods, and backjumping to implicated
decisions, it avoids regenerating suffixes that cannot repair the true cause.
The controlled study confirms the expected advantage under long-range
dependencies.  Across the four end-to-end benchmarks, \method uses 14.8\%
fewer generated tokens than chronological repair, with higher total compute
at the reported operating point, and the threshold sweep quantifies the
trade-off between semantic reuse and pruning safety.

\section*{Limitations}

Our end-to-end evaluation uses a single generator--verifier pair and a frozen
candidate lattice.  This design isolates the effect of the repair policy, but
leaves transfer to other model families and the benefit of steering
generation with nogoods in the prompt to future work.  At the reported
operating point, the accuracy gains over chronological repair are modest, and
verification currently offsets the savings in generated tokens; cheaper
attribution would let these savings carry over to total compute.  Finally,
the safety guarantees assume sound conflicts and an error-free matcher.  For
learned components, we therefore measure unsafe pruning explicitly, and
conservative matching keeps it below 1\% at the default threshold.

\bibliography{references}

@inproceedings{wei2022chain,
  title = {Chain-of-Thought Prompting Elicits Reasoning in Large Language Models},
  author = {Wei, Jason and Wang, Xuezhi and Schuurmans, Dale and Bosma, Maarten and Xia, Fei and Chi, Ed and Le, Quoc V. and Zhou, Denny},
  booktitle = {Advances in Neural Information Processing Systems},
  year = {2022}
}

@inproceedings{kojima2022large,
  title = {Large Language Models are Zero-Shot Reasoners},
  author = {Kojima, Takeshi and Gu, Shixiang Shane and Reid, Machel and Matsuo, Yutaka and Iwasawa, Yusuke},
  booktitle = {Advances in Neural Information Processing Systems},
  year = {2022}
}

@inproceedings{wang2023self,
  title = {Self-Consistency Improves Chain of Thought Reasoning in Language Models},
  author = {Wang, Xuezhi and Wei, Jason and Schuurmans, Dale and Le, Quoc V. and Chi, Ed and Narang, Sharan and Chowdhery, Aakanksha and Zhou, Denny},
  booktitle = {International Conference on Learning Representations},
  year = {2023}
}

@inproceedings{yao2023tree,
  title = {Tree of Thoughts: Deliberate Problem Solving with Large Language Models},
  author = {Yao, Shunyu and Yu, Dian and Zhao, Jeffrey and Shafran, Izhak and Griffiths, Thomas L. and Cao, Yuan and Narasimhan, Karthik},
  booktitle = {Advances in Neural Information Processing Systems},
  year = {2023}
}

@inproceedings{hao2023reasoning,
  title = {Reasoning with Language Model is Planning with World Model},
  author = {Hao, Shibo and Gu, Yi and Ma, Haodi and Hong, Joshua Jiahua and Wang, Zhen and Wang, Daisy Zhe and Hu, Zhiting},
  booktitle = {Proceedings of the 2023 Conference on Empirical Methods in Natural Language Processing},
  pages = {8154--8173},
  year = {2023},
  doi = {10.18653/v1/2023.emnlp-main.507}
}

@inproceedings{shinn2023reflexion,
  title = {Reflexion: Language Agents with Verbal Reinforcement Learning},
  author = {Shinn, Noah and Cassano, Federico and Gopinath, Ashwin and Narasimhan, Karthik and Yao, Shunyu},
  booktitle = {Advances in Neural Information Processing Systems},
  year = {2023}
}

@article{snell2024scaling,
  title = {Scaling {LLM} Test-Time Compute Optimally can be More Effective than Scaling Model Parameters},
  author = {Snell, Charlie and Lee, Jaehoon and Xu, Kelvin and Kumar, Aviral},
  journal = {arXiv preprint arXiv:2408.03314},
  year = {2024}
}

@article{cobbe2021training,
  title = {Training Verifiers to Solve Math Word Problems},
  author = {Cobbe, Karl and Kosaraju, Vineet and Bavarian, Mohammad and Chen, Mark and Jun, Heewoo and Kaiser, Lukasz and Plappert, Matthias and Tworek, Jerry and Hilton, Jacob and Nakano, Rei and Hesse, Christopher and Schulman, John},
  journal = {arXiv preprint arXiv:2110.14168},
  year = {2021}
}

@article{uesato2022solving,
  title = {Solving Math Word Problems with Process- and Outcome-Based Feedback},
  author = {Uesato, Jonathan and Kushman, Nate and Kumar, Ramana and Song, Francis and Siegel, Noah and Wang, Lisa and Creswell, Antonia and Irving, Geoffrey and Higgins, Irina},
  journal = {arXiv preprint arXiv:2211.14275},
  year = {2022}
}

@article{lightman2023verify,
  title = {Let's Verify Step by Step},
  author = {Lightman, Hunter and Kosaraju, Vineet and Burda, Yura and Edwards, Harri and Baker, Bowen and Lee, Teddy and Leike, Jan and Schulman, John and Sutskever, Ilya and Cobbe, Karl},
  journal = {arXiv preprint arXiv:2305.20050},
  year = {2023}
}

@article{ginsberg1993dynamic,
  title = {Dynamic Backtracking},
  author = {Ginsberg, Matthew L.},
  journal = {Journal of Artificial Intelligence Research},
  volume = {1},
  pages = {25--46},
  year = {1993}
}

@article{marques1999grasp,
  title = {{GRASP}: A Search Algorithm for Propositional Satisfiability},
  author = {Marques-Silva, Jo{\~a}o P. and Sakallah, Karem A.},
  journal = {IEEE Transactions on Computers},
  volume = {48},
  number = {5},
  pages = {506--521},
  year = {1999},
  doi = {10.1109/12.769433}
}

@inproceedings{hendrycks2021math,
  title = {Measuring Mathematical Problem Solving with the {MATH} Dataset},
  author = {Hendrycks, Dan and Burns, Collin and Kadavath, Saurav and Arora, Akul and Basart, Steven and Tang, Eric and Song, Dawn and Steinhardt, Jacob},
  booktitle = {Advances in Neural Information Processing Systems},
  year = {2021}
}

@article{rein2024gpqa,
  title = {{GPQA}: A Graduate-Level Google-Proof Q\&A Benchmark},
  author = {Rein, David and Hou, Betty Li and Stickland, Asa Cooper and Petty, Jackson and Pang, Richard Yuanzhe and Dirani, Julien and Michael, Julian and Bowman, Samuel R.},
  journal = {Proceedings of Machine Learning Research},
  volume = {235},
  pages = {39253--39281},
  year = {2024}
}

@article{suzgun2023challenging,
  title = {Challenging {BIG-Bench} Tasks and Whether Chain-of-Thought Can Solve Them},
  author = {Suzgun, Mirac and Scales, Nathan and Sch{\"a}rli, Nathanael and Gehrmann, Sebastian and Tay, Yi and Chung, Hyung Won and Chowdhery, Aakanksha and Le, Quoc V. and Chi, Ed H. and Zhou, Denny and Wei, Jason},
  journal = {Transactions on Machine Learning Research},
  year = {2023}
}

@inproceedings{xiong2026enhancing,
  title={Enhancing language model reasoning with structured multi-level modeling},
  author={Xiong, Siheng and Payani, Ali and Fekri, Faramarz},
  booktitle={International Conference on Learning Representations},
  volume={2026},
  pages={36557--36610},
  year={2026}
}

@inproceedings{xiong2025deliberate,
  title={Deliberate reasoning in language models as structure-aware planning with an accurate world model},
  author={Xiong, Siheng and Payani, Ali and Yang, Yuan and Fekri, Faramarz},
  booktitle={Proceedings of the 63rd Annual Meeting of the Association for Computational Linguistics (Volume 1: Long Papers)},
  pages={31900--31931},
  year={2025}
}

@inproceedings{zhou2023least,
  title = {Least-to-Most Prompting Enables Complex Reasoning in Large Language Models},
  author = {Zhou, Denny and Sch{\"a}rli, Nathanael and Hou, Le and Wei, Jason and Scales, Nathan and Wang, Xuezhi and Schuurmans, Dale and Cui, Claire and Bousquet, Olivier and Le, Quoc and Chi, Ed},
  booktitle = {International Conference on Learning Representations},
  year = {2023}
}

@inproceedings{creswell2023selection,
  title = {Selection-Inference: Exploiting Large Language Models for Interpretable Logical Reasoning},
  author = {Creswell, Antonia and Shanahan, Murray and Higgins, Irina},
  booktitle = {International Conference on Learning Representations},
  year = {2023}
}

@inproceedings{besta2024graph,
  title = {Graph of Thoughts: Solving Elaborate Problems with Large Language Models},
  author = {Besta, Maciej and Blach, Nils and Kubicek, Ales and Gerstenberger, Robert and Podstawski, Michal and Gianinazzi, Lukas and Gajda, Joanna and Lehmann, Tomasz and Niewiadomski, Hubert and Nyczyk, Piotr and Hoefler, Torsten},
  booktitle = {Proceedings of the AAAI Conference on Artificial Intelligence},
  year = {2024}
}

@inproceedings{zhou2024language,
  title = {Language Agent Tree Search Unifies Reasoning, Acting, and Planning in Language Models},
  author = {Zhou, Andy and Yan, Kai and Shlapentokh-Rothman, Michal and Wang, Haohan and Wang, Yu-Xiong},
  booktitle = {International Conference on Machine Learning},
  year = {2024}
}

@inproceedings{madaan2023self,
  title = {Self-Refine: Iterative Refinement with Self-Feedback},
  author = {Madaan, Aman and Tandon, Niket and Gupta, Prakhar and Hallinan, Skyler and Gao, Luyu and Wiegreffe, Sarah and Alon, Uri and Dziri, Nouha and Prabhumoye, Shrimai and Yang, Yiming and Gupta, Shashank and Majumder, Bodhisattwa Prasad and Hermann, Katherine and Welleck, Sean and Yazdanbakhsh, Amir and Clark, Peter},
  booktitle = {Advances in Neural Information Processing Systems},
  year = {2023}
}

@inproceedings{huang2024large,
  title = {Large Language Models Cannot Self-Correct Reasoning Yet},
  author = {Huang, Jie and Chen, Xinyun and Mishra, Swaroop and Zheng, Huaixiu Steven and Yu, Adams Wei and Song, Xinying and Zhou, Denny},
  booktitle = {International Conference on Learning Representations},
  year = {2024}
}

@inproceedings{wang2024math,
  title = {Math-Shepherd: Verify and Reinforce {LLMs} Step-by-step without Human Annotations},
  author = {Wang, Peiyi and Li, Lei and Shao, Zhihong and Xu, R. X. and Dai, Damai and Li, Yifei and Chen, Deli and Wu, Y. and Sui, Zhifang},
  booktitle = {Proceedings of the 62nd Annual Meeting of the Association for Computational Linguistics},
  year = {2024}
}

@inproceedings{gao2023pal,
  title = {{PAL}: Program-aided Language Models},
  author = {Gao, Luyu and Madaan, Aman and Zhou, Shuyan and Alon, Uri and Liu, Pengfei and Yang, Yiming and Callan, Jamie and Neubig, Graham},
  booktitle = {International Conference on Machine Learning},
  year = {2023}
}

@inproceedings{pan2023logic,
  title = {Logic-{LM}: Empowering Large Language Models with Symbolic Solvers for Faithful Logical Reasoning},
  author = {Pan, Liangming and Albalak, Alon and Wang, Xinyi and Wang, William Yang},
  booktitle = {Findings of the Association for Computational Linguistics: EMNLP 2023},
  year = {2023}
}

@article{stallman1977forward,
  title = {Forward Reasoning and Dependency-Directed Backtracking in a System for Computer-Aided Circuit Analysis},
  author = {Stallman, Richard M. and Sussman, Gerald J.},
  journal = {Artificial Intelligence},
  volume = {9},
  number = {2},
  pages = {135--196},
  year = {1977}
}

@article{doyle1979truth,
  title = {A Truth Maintenance System},
  author = {Doyle, Jon},
  journal = {Artificial Intelligence},
  volume = {12},
  number = {3},
  pages = {231--272},
  year = {1979}
}

@article{dechter1990enhancement,
  title = {Enhancement Schemes for Constraint Processing: Backjumping, Learning, and Cutset Decomposition},
  author = {Dechter, Rina},
  journal = {Artificial Intelligence},
  volume = {41},
  number = {3},
  pages = {273--312},
  year = {1990}
}

@article{prosser1993hybrid,
  title = {Hybrid Algorithms for the Constraint Satisfaction Problem},
  author = {Prosser, Patrick},
  journal = {Computational Intelligence},
  volume = {9},
  number = {3},
  pages = {268--299},
  year = {1993}
}

@inproceedings{moskewicz2001chaff,
  title = {Chaff: Engineering an Efficient {SAT} Solver},
  author = {Moskewicz, Matthew W. and Madigan, Conor F. and Zhao, Ying and Zhang, Lintao and Malik, Sharad},
  booktitle = {Proceedings of the 38th Design Automation Conference},
  pages = {530--535},
  year = {2001}
}

@article{grattafiori2024llama,
  title = {The {Llama} 3 Herd of Models},
  author = {Grattafiori, Aaron and Dubey, Abhimanyu and Jauhri, Abhinav and Pandey, Abhinav and others},
  journal = {arXiv preprint arXiv:2407.21783},
  year = {2024}
}

@article{yang2024qwen25,
  title = {{Qwen2.5} Technical Report},
  author = {{Qwen Team} and Yang, An and Yang, Baosong and others},
  journal = {arXiv preprint arXiv:2412.15115},
  year = {2024}
}

\clearpage
\appendix

\section{Claim Normalization and Record Prompt}
\label{app:normalization}

\paragraph{Normalization.}
Claims are normalized deterministically rather than by a language model,
which could silently change their meaning.  The procedure consists of the
following steps.
\begin{itemize}
    \item Apply Unicode NFKC normalization, collapse whitespace, and map
    mathematical symbols to a single canonical form.
    \item Convert integers, decimals, and fractions to canonical numeric
    values.
    \item Convert quantities with units to a canonical unit and value.
    \item Rewrite equations in the form $\ldots=0$ and order commutative terms
    canonically.
    \item Map multiple-choice answers to fixed option identifiers.
    \item Preserve negation, quantifiers, modal words, and entity
    identifiers.
    \item If a claim cannot be parsed, normalize only its surface text and
    never substitute synonyms.
\end{itemize}
The SHA-256 hash of the canonical JSON serialization of the normalized
structure serves as the key for exact matching.

\paragraph{Record prompt.}
After each reasoning step, the generator receives the following instruction.
\begin{small}
\begin{verbatim}
After each reasoning step, output exactly one
JSON record:

{
  "claim": "<one atomic declarative proposition>",
  "depends_on": [<IDs of every earlier claim
                  needed to justify it>],
  "answer_state": {
    "status": "continue" | "final",
    "answer": null | "<normalized final answer>"
  }
}

The claim must be independently falsifiable.
Preserve entity identity, negation, quantifiers,
numerical values, units, and option labels. Split
multiple propositions into separate steps.
depends_on must include every earlier claim whose
removal would invalidate this claim. Do not
include explanations or Markdown inside the JSON
record.
\end{verbatim}
\end{small}

\section{Baseline Configurations}
\label{app:baselines}

\paragraph{Chronological repair.}
Chronological repair shares every component of \method except the repair
policy: the generator and verifier checkpoints, the structured-record prompt
and normalization procedure of Appendix~\ref{app:normalization}, the
dependency audit, the decoding parameters, the verification schedule, and the
token budget.  After a rejection, it revises the most recent decision and
stores no nogoods.  It performs neither conflict minimization nor semantic
matching, so it incurs no matching tokens.

\paragraph{Tree of Thoughts.}
Tree of Thoughts uses the same generator and record schema as \method and
runs breadth-first search with branching factor 2, beam width 4, and a
maximum depth of 16 structured decisions.  The same verifier assigns a
feasibility score to each partial trace with temperature 0, and ties are
broken by generation order.  Search stops when it reaches a budget of 16,384
generated tokens, 16 terminated traces, or depth 16.  It returns the complete
trace with the highest score among those the verifier accepts.  All evaluator
tokens are counted in $C_V$.

\section{Candidate Lattice and Metric Definitions}
\label{app:metrics}

\paragraph{Lattice construction.}
For each problem, we pre-generate a candidate DAG that does not depend on the
search strategy.
\begin{itemize}
    \item Every prefix receives exactly two successors.  The sampling seed of
    each successor is determined by the problem identifier, the prefix hash,
    and the child index.
    \item The maximum depth is 16 decisions, and a lattice is truncated at 256
    nodes or 16 terminal traces.
    \item Generation prompts do not contain nogoods.  Nogoods only filter
    nodes during search.
    \item All methods traverse the same DAG.  Pre-generation cost is not
    charged to any method; each method pays only for the tokens of the nodes
    it actually visits.
\end{itemize}

\paragraph{Metrics.}
Let $N$ be the number of problems.  For problem $i$, let $L_i$ be the set of
terminal traces of its frozen lattice, $C_i\subseteq L_i$ the traces with a
correct answer, and $B_i^v$ the set of unique nodes pruned by variant $v$.
For a terminal trace $t$, $\operatorname{path}(t)$ is the set of nodes on its
path from the root.  For a node $p$, $\operatorname{Desc}(p)$ is the set of
terminal traces in its subtree.
\begin{enumerate}
    \item \emph{Oracle lattice reachability}:
    \[
    R=\frac{100}{N}\sum_i \mathbf{1}[C_i\neq\varnothing].
    \]
    \item \emph{Post-pruning ceiling}:
    \[
    \begin{aligned}
    R_v=\frac{100}{N}\sum_i
    \mathbf{1}\bigl[&\exists\,t\in C_i:\\
    &\operatorname{path}(t)\cap B_i^v=\varnothing\bigr].
    \end{aligned}
    \]
    \item \emph{Last-correct-path loss}: $L_v=R-R_v$ in percentage points,
    computed from unrounded values.
    \item \emph{Unsafe pruning}: the percentage of unique pruned nodes whose
    subtree contains at least one correct terminal trace,
    \[
    100\,\frac{\sum_i\sum_{p\in B_i^v}
    \mathbf{1}[\operatorname{Desc}(p)\cap C_i\neq\varnothing]}
    {\sum_i|B_i^v|}.
    \]
    \item \emph{Semantic reuse}: among block events that actually prune a
    node, the percentage in which at least one claim fails exact matching but
    passes bidirectional entailment.  If several nogoods match, the first in
    a fixed nogood-identifier order is recorded.
    \item \emph{Repeated-conflict rate}: the percentage of conflict
    extractions whose minimized conflict signature has already occurred on
    the same problem.  The signature is the tuple of sorted normalized-claim
    hashes, the normalized predicate hash, and the failure code.
\end{enumerate}

\end{document}